\documentclass[10pt,twocolumn,letterpaper]{article}

\usepackage[T1]{fontenc}
\usepackage[pagenumbers]{cvpr}

\let\originalttdefault\ttdefault
\usepackage[scaled=0.95]{inconsolata}
\let\ttdefault\originalttdefault
\DeclareTextFontCommand{\routingfont}{\fontfamily{zi4}\selectfont}
\newcommand{\routetag}[1]{\text{\routingfont{#1}}}
\usepackage{algorithm}
\usepackage{algpseudocode}
\usepackage{multirow}
\usepackage{pifont}
\usepackage{colortbl}
\graphicspath{{figures/}}
\definecolor{trainingfree}{RGB}{232,244,233}
\definecolor{trainingbased}{RGB}{231,240,251}
\newcommand{\tfmethod}[1]{\cellcolor{trainingfree}#1}
\newcommand{\tbmethod}[1]{\cellcolor{trainingbased}#1}
\newsavebox{\ovotablebox}
\newlength{\ovostatwidth}
\usepackage{listings}
\usepackage[most]{tcolorbox}
\definecolor{promptCaptionBg}{RGB}{246,247,249}
\definecolor{promptCaptionFrame}{RGB}{95,102,112}
\definecolor{promptPerceiveBg}{RGB}{242,247,254}
\definecolor{promptPerceiveFrame}{RGB}{59,118,168}
\definecolor{promptRecallBg}{RGB}{245,243,249}
\definecolor{promptRecallFrame}{RGB}{123,98,158}
\definecolor{promptAnswerBg}{RGB}{253,245,238}
\definecolor{promptAnswerFrame}{RGB}{199,116,66}

\lstdefinestyle{promptcode}{
    basicstyle=\fontsize{7.0}{8.2}\fontfamily{zi4}\selectfont,
    columns=fullflexible,
    keepspaces=true,
    breaklines=true,
    breakatwhitespace=true,
    breakindent=0pt,
    showstringspaces=false,
    upquote=true,
    literate={-}{{-}}1,
    aboveskip=0pt,
    belowskip=0pt,
    xleftmargin=0pt,
    xrightmargin=0pt,
}
\makeatletter
\lst@AddToHook{OnEmptyLine}{\vspace{-0.55\baselineskip}}
\makeatother

\newenvironment{promptfigure}{%
    \par\addvspace{8pt}\noindent\begingroup
    \captionsetup{type=figure,aboveskip=4pt,belowskip=0pt}%
}{%
    \endgroup\par\addvspace{10pt}%
}

\newtcolorbox{promptstagebox}[4][]{
    enhanced,
    breakable,
    width=\linewidth,
    colback=#3,
    colframe=#4,
    colbacktitle=#4,
    coltitle=white,
    fonttitle=\sffamily\bfseries\footnotesize,
    fontupper=\fontsize{7.0}{8.2}\selectfont,
    fontlower=\fontsize{7.0}{8.2}\selectfont,
    title={#2},
    boxrule=0.6pt,
    arc=2pt,
    top=2.5pt,
    bottom=2.5pt,
    left=4pt,
    right=4pt,
    toptitle=1.8pt,
    bottomtitle=1.8pt,
    pad at break=2.5pt,
    before skip=0pt,
    after skip=3.5pt,
    segmentation style={#4!55, dashed, line width=0.5pt},
    middle=2.5pt,
    #1
}

\newcommand{\promptsublabel}[2]{%
    {\sffamily\bfseries\scriptsize\color{#1}#2}\par\vspace{1.5pt}%
}

\definecolor{cvprblue}{rgb}{0.21,0.49,0.74}
\usepackage[breaklinks,colorlinks,allcolors=cvprblue]{hyperref}

\title{ReMind: Selective Memory Access for Streaming Video Understanding}
\newcommand{\preprintauthors}{Yi Lu, Yutong Feng, Tong Bu, Zhebo Wang, Zhaofei Yu, Ge Li}

\author{%
    Yi Lu\textsuperscript{1}\quad
    Yutong Feng\textsuperscript{2}\quad
    Tong Bu\textsuperscript{1}\quad
    Zhebo Wang\textsuperscript{3}\quad
    Zhaofei Yu\textsuperscript{1}\quad
    Ge Li\textsuperscript{1}\\
    {\small
        \textsuperscript{1}\,Peking University\qquad
        \textsuperscript{2}\,Alibaba Group\qquad
        \textsuperscript{3}\,Zhejiang University
    }
}

\hypersetup{pdftitle={\thetitle},pdfauthor={\preprintauthors}}

\begin{document}
\maketitle
\raggedbottom

\begin{abstract}
Streaming video understanding requires vision--language models (VLMs) to interpret continuous video streams in real time, answering queries about both the current scene and past events.
Existing methods focus on retaining richer historical memory, but unconditionally feeding it to VLM context causes two forms of interference: unnecessary history degrades real-time perception when recent frames already suffice, and irrelevant content amongst retrieved frames obscures key evidence when past recall is needed.
Inspired by selective attention and working memory mechanisms in human cognition, we propose ReMind, a selective memory access framework that decides whether history is needed and which recalled observations to use.
When recent observations suffice, ReMind answers directly; otherwise, it retrieves candidates from multimodal episodic memory, selects query-relevant historical frames, and assembles them with event captions and intact recent observations into a compact working memory for answering.
As a prototype to validate this workflow, the base ReMind uses a single frozen VLM to execute all stages in a generative manner.
To accelerate query routing and evidence selection, ReMind-J introduces Jev for direct routing and parallel frame selection.
Experiments on OVO-Bench and StreamingBench across three VLM backbones demonstrate enhanced real-time perception and historical tracing capability, with ablations confirming the benefits of both adaptive routing and post-retrieval selection.
On OVO-Bench with Qwen3-VL-8B, ReMind-J achieves an approximately $4\times$ speedup over generative ReMind with comparable accuracy, while its fine-tuned variant, ReMind-JS, reaches 78.50\% Overall accuracy at lower mean answer latency than the baseline.
\end{abstract}

\section{Introduction}
\label{sec:intro}

\begin{figure}[t]
    \centering
    \includegraphics[width=\linewidth]{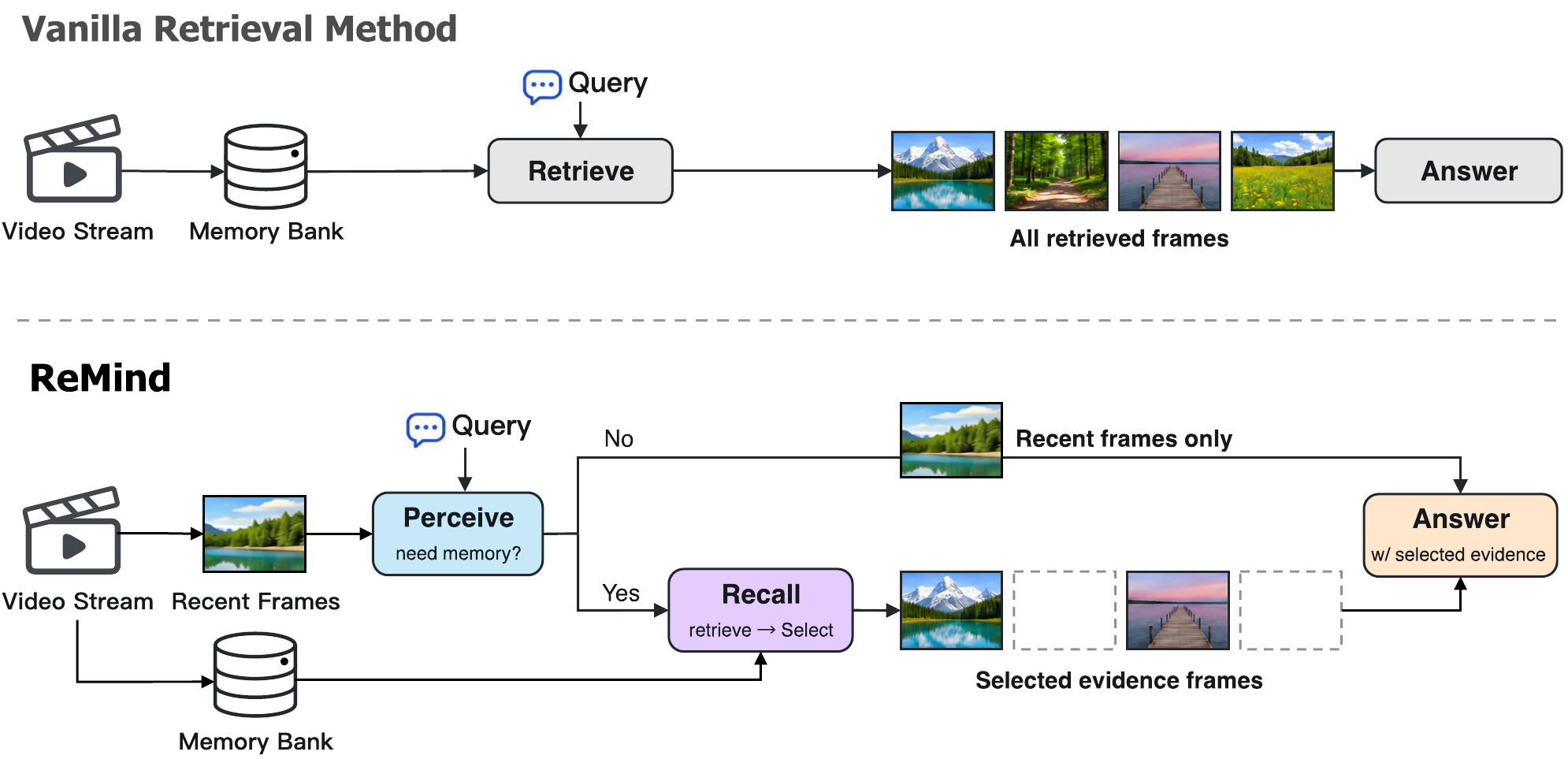}
    \caption{Selective memory access for streaming video understanding.
    Top: a vanilla retrieval pipeline supplies retrieved history to the answering model for every query.
    Bottom: ReMind decides \emph{whether} history is needed and \emph{which} retrieved frames to retain, answering from recent observations alone or from working memory assembled with selected historical evidence.}
    \label{fig:teaser}
\end{figure}


Real-world visual experience never comes with a replay button; it unfolds moment by moment as a continuous, open-ended stream. Enabling vision--language models (VLMs) to see and reason within this live flow is the central challenge of streaming video understanding: a model must interpret the evolving world on the fly and answer queries based on the video observed so far under limited storage and computational budgets with minimal latency.
This capability is foundational to real-world interactive systems, such as embodied robots, augmented-reality (AR) assistants, and assembly-line monitors that must track and respond to changing environments.
Their queries span distinct temporal scopes: recognizing an object in the current scene, recalling where a tool was placed earlier, or judging how a prior operation affects the present state.
Effective streaming video understanding therefore requires both accurate perception of the present and access to historical events when the query demands it~\cite{meng2026watch}.

To handle growing video history under bounded budgets, recent methods use visual token pruning and merging~\cite{yao2025timechatonline,xie2026fluxmem}, KV-cache retrieval~\cite{di2025rekv,zhang2026hermes}, and structured memory banks~\cite{zeng2025streamforest,liang2026oasis} to retain and access past information.
Underlying these approaches is the expectation that richer memory naturally leads to stronger streaming comprehension.
However, SimpleStream~\cite{shen2026simplestream} finds that an off-the-shelf VLM using only a few recent frames can match or surpass specialized streaming video memory systems on standard benchmarks.
Its controlled Visual-RAG experiments further show that appending retrieved history improves some backward-tracing tasks while degrading several real-time perception tasks.
These findings expose a tension: historical context can support recall of the past while weakening perception of the present.

This phenomenon arises because unconditionally supplying history corpus introduces two forms of interference that dilute relevant evidence~\cite{ge2026selectstream}.
When recent observations already suffice, historical context interferes with current perception: unrelated past events or states compete with present visual evidence and mislead current-scene judgment.
Even when memory of the past is needed, recalled historical context can interfere with one another: retrieved candidates often mix key evidence with repetitive observations and superficially related events, obscuring critical clues or confusing relationships across time and states.
Addressing these two sources of interference therefore comes down to two selection problems: deciding \emph{whether} history is needed for the current query, and \emph{which} recalled observations should participate in answering.

Human cognition offers a guiding principle: the use of remembered information is selectively controlled by current task demands.
Attention prioritizes both external inputs and internal representations; \emph{internal selective attention} directs processing toward remembered content relevant to current behavior~\cite{griffin2003orienting,vanede2023attention}.
Accessing memory can nevertheless activate competing representations, requiring \emph{post-retrieval selection} to resolve competition among them~\cite{badre2005dissociable,badre2007left}.
The information made available for ongoing activity can be held and organized in \emph{working memory}: visual-memory studies show that recalled content can be screened and combined~\cite{fukuda2017buffers}, while efficient exclusion of irrelevant inputs supports visual working-memory performance~\cite{vogel2005access}.
The \emph{episodic buffer} account further describes how information from different modalities and long-term memory can be integrated within a limited temporary workspace~\cite{baddeley2000buffer}.
Together, these findings motivate selecting recalled information according to current task demands and organizing it with present observations into a compact working memory for answering.

Guided by this principle, we propose ReMind, a \emph{selective memory access} framework that determines \emph{whether} history is needed and \emph{which} historical observations should enter the working memory used for answering if needed (Figure~\ref{fig:teaser}).
ReMind stores streaming events in the form of multimodal episodic memory, where \emph{Visual Traces} preserve raw visual frames and \emph{Event Captions} provide textual  descriptions.
For each query, \ensuremath{\mathsf{Perceive}} inspects the query and recent observations to output a routing decision, proceeding directly to \ensuremath{\mathsf{Answer}} when recent evidence suffices.
When history is needed, \ensuremath{\mathsf{Recall}} retrieves candidate frames through visual and textual matching, then uses the VLM's own understanding and judgment capabilities to select historical observations that truly support the answer.
It chronologically assembles the selected frames, their event captions, and the intact recent observations into multimodal working memory.
Both paths lead to the same \ensuremath{\mathsf{Answer}} module, using recent evidence alone or the working memory augmented with selected history.

We first instantiate the base ReMind as a prototype to validate the selective memory access workflow, using a frozen VLM to execute routing, selection, and answering generatively.
However, generative routing and selection require autoregressive decoding, with substantial latency arising especially from generating judgments and selection decisions for candidate frames one by one.
Inspired by dual-process theory~\cite{evans2013dual}, we divide the work between a fast decision model (System1) for routing and selection and a generative VLM (System2) for query answering.
ReMind-J implements this division with a fast pretrained Jev-style decision module~\cite{seanliu_jevvision,valen2026} that directly produces routing and frame-selection decisions, reducing generative execution overhead while retaining the model's own understanding and judgment capabilities.
ReMind-JS fully fine-tunes Jev for routing and trains an answer LoRA for the VLM, while using consistency targets to preserve pretrained frame-selection behavior.

Our contributions are threefold:
\begin{itemize}
    \item We propose ReMind, a selective memory access framework for streaming video understanding that determines both whether to recall history and which retrieved observations should support answering. It constructs query-specific multimodal working memory by combining selected historical frames and event captions with intact recent observations.
    \item We develop ReMind-J to execute routing and parallel frame selection through direct Jev decisions, reducing the autoregressive overhead of generative memory control. ReMind-JS further adapts routing and answer generation through supervised fine-tuning while preserving pretrained frame-selection behavior.
    \item We empirically validate ReMind across multiple VLM backbones and streaming video benchmarks, demonstrating strong real-time perception and historical reasoning, with its Jev-based variants achieving a favorable balance of accuracy, input token usage, and answer latency.
\end{itemize}

\section{Related Work}
\label{sec:related}

\paragraph{Memory for Streaming Video Understanding.}
Streaming video understanding requires VLMs to answer queries causally from the observed video prefix, supporting both immediate perception and historical recall~\cite{lin2024streamingbench,niu2025ovobench,xiong2025streamchat}.
Early frameworks combine online generation with streaming instruction tuning~\cite{chen2024videollmonline,chen2025livecc}, progressive feature compression~\cite{qian2024videostreaming}, or perception--decision--reaction pipelines~\cite{qian2025dispider}.
Recent work extends these capabilities to infinite-horizon processing~\cite{xu2026streamingvlm}, simultaneous watching and thinking~\cite{guan2026vst,meng2026watch}, and always-on assistance~\cite{lu2026aura}, increasing the need for efficient access to past events.
To retain history within bounded context budgets, memory mechanisms range from visual-token pruning~\cite{yao2025timechatonline} and key--value (KV) cache retrieval~\cite{di2025rekv} to hierarchical KV memory~\cite{zhang2026hermes}.
Explicit memory banks organize observations through fixed slots~\cite{zhang2025flashvstream}, memory-enhanced interaction~\cite{xiong2025streamchat}, event trees~\cite{zeng2025streamforest}, or adaptive hierarchies~\cite{xie2026fluxmem,liang2026oasis}.
SimpleStream~\cite{shen2026simplestream} identify a perception--memory trade-off: indiscriminately injecting retrieved or compressed history into the active context causes irrelevant cues to compete for attention, diluting evidence and degrading present-scene perception.

\paragraph{Constructive Memory and Working Memory.}
Constructive memory adapts stored information to current demands~\cite{schacter2012constructive}.
Baddeley's episodic buffer provides a temporary workspace for integrating multimodal information with long-term memory~\cite{baddeley2000buffer}.
Neural evidence shows that retrieved visual information enters working memory with capacity limits resembling perceptual encoding~\cite{fukuda2017buffers}.
MemHarness~\cite{wu2026memharness} trains agents through reinforcement learning to reconstruct retrieved experiences into state-conditioned guidance.
ReMind constructs an explicit visual working memory from selected historical images, event captions, and recent observations, preserving original visual evidence for query-specific answering.

\paragraph{Jev and Typed Decision Models.}
Jev~\cite{almeida2026jev} replaces autoregressive generation for bounded semantic judgments with single-pass, calibrated probability readouts over typed primitives: categorical selection (\texttt{Choice}), binary verification (\texttt{NoUL}), and ordinal grading (\texttt{Score}).
Extensions develop frozen-backbone readout debiasing~\cite{zhang2026anyjev,li2026llm2jev}, set-conditioned option memory~\cite{li2026jeva}, and multimodal decisions over shared visual contexts and visual candidates~\cite{omnijev2026onejev,yu2026visualjev,li2026iris}.
Recent systems pair fast Jev controllers with generative LLM reasoners for agent control~\cite{wu2026reflex} and conversational memory management~\cite{jiang2026jevmem,wang2026mnemon}.
ReMind-J and ReMind-JS apply this division to streaming video with a Jev decision model and a generative VLM: a \texttt{Choice} head routes queries, and a \texttt{NoUL} head selects historical frames in parallel within a single pass, followed by generative answering.

\section{Method}
\label{sec:method}

\begin{figure*}[t]
    \centering
    \includegraphics[width=\textwidth]{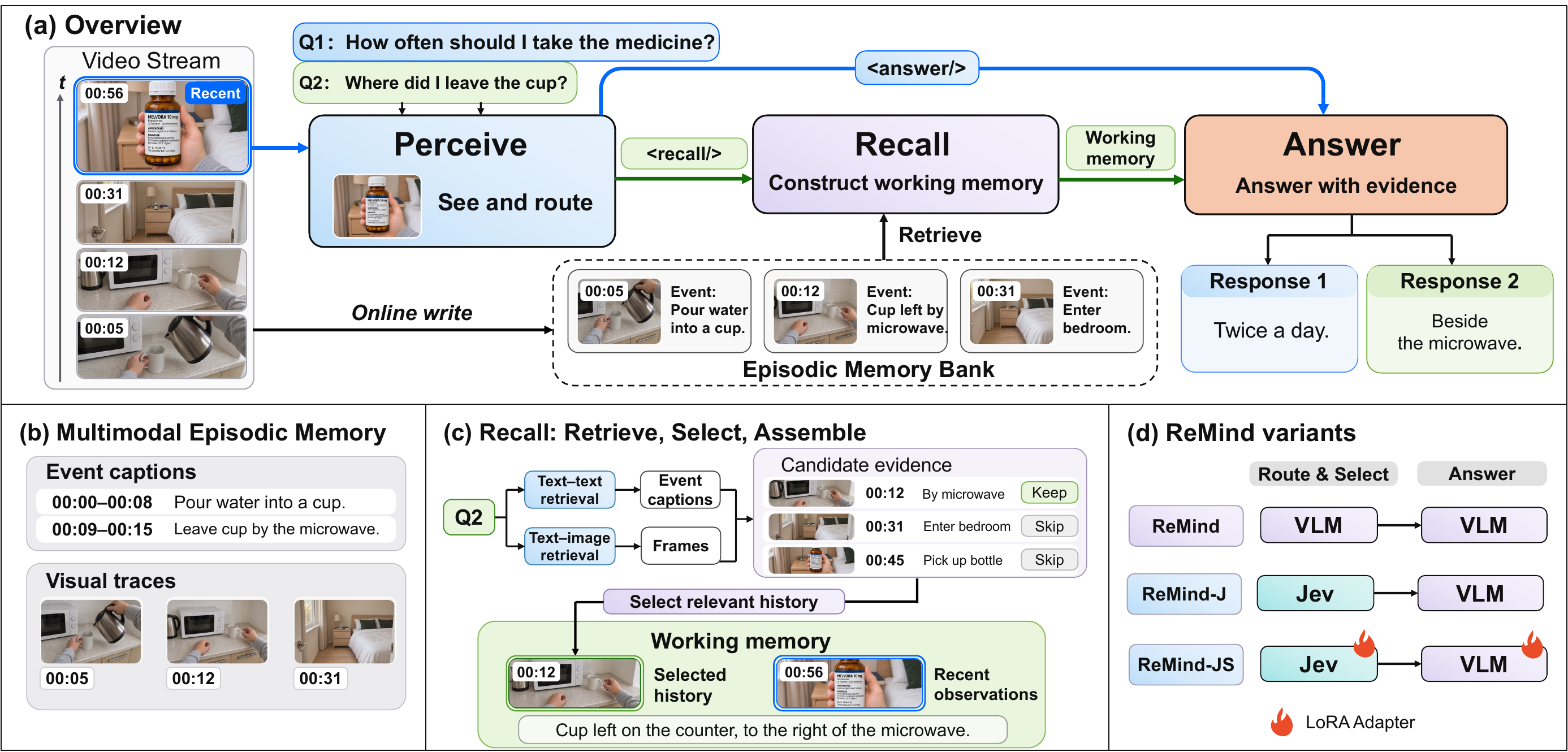}
    \caption{Overview of ReMind.
    (a) $\mathsf{Perceive}$ routes each query to direct answering from recent observations (blue) or historical recall (green).
    (b) The episodic memory stores timestamped visual traces and aligned event captions as the stream unfolds.
    (c) $\mathsf{Recall}$ retrieves candidates through text--text and text--image matching, selects relevant historical frames, and assembles them with event captions and recent observations into working memory for $\mathsf{Answer}$.
    (d) ReMind uses a VLM for routing, selection, and answering; ReMind-J replaces routing and selection with Jev; ReMind-JS fully fine-tunes Jev and trains a LoRA adapter for the answering VLM.}
    \label{fig:pipeline}
\end{figure*}

\paragraph{Problem Formulation and Overview.}
Given a continuous video stream, at query timestamp $t$ the system can access only the causally observed video prefix $\mathcal{V}_t = \{f_i\}_{t_i \le t}$ and answer a user query $q$ under bounded memory with minimized delay.
As illustrated in Figure~\ref{fig:pipeline}, ReMind maintains an online multimodal episodic memory $\mathcal{M}_t$ alongside a recent perceptual window $\mathcal{R}_t$, and processes each query through at most three functional stages (Eq.~\eqref{eq:adaptive_paths}):
\begin{equation}
\ensuremath{\mathsf{Perceive}(\mathcal{R}_t)} \rightarrow
\begin{cases}
    \ensuremath{\mathsf{Answer}(\mathcal{R}_t)} \rightarrow \hat{a},\\
    \ensuremath{\mathsf{Recall}(\mathcal{M}_t)} \rightarrow \ensuremath{\mathsf{Answer}(\mathcal{W}_q)} \rightarrow \hat{a}.
\end{cases}
\label{eq:adaptive_paths}
\end{equation}
Specifically, \ensuremath{\mathsf{Perceive}} evaluates whether $\mathcal{R}_t$ suffices to answer $q$ (proceeding directly to \ensuremath{\mathsf{Answer}} with $\mathcal{R}_t$ if so, or invoking \ensuremath{\mathsf{Recall}} otherwise); \ensuremath{\mathsf{Recall}} retrieves frames and events from $\mathcal{M}_t$ and further selects key historical evidence supporting the query to construct a compact multimodal working memory $\mathcal{W}_q$ for \ensuremath{\mathsf{Answer}} to generate the final response $\hat{a}$.

We instantiate this paradigm in three progressive variants that share the same pipeline but differ in stage execution:
\begin{itemize}
    \item ReMind: A training-free prototype that validates ReMind's core paradigm using a single frozen VLM to execute all stages in a generative manner.
    \item ReMind-J: Replaces generative control with a pretrained Jev decision module to accelerate \ensuremath{\mathsf{Perceive}} and especially \ensuremath{\mathsf{Recall}}, substantially reducing response latency without task fine-tuning.
    \item ReMind-JS: Adapts query routing and answering through task-specific supervised fine-tuning while preserving Jev's pretrained frame-selection behavior.
\end{itemize}

\subsection{Multimodal Episodic Memory}
\label{sec:episodic_memory}

To support both semantic event lookup and fine-grained visual inspection, ReMind partitions the observed video stream $\mathcal{V}_t$ into $K$ temporally adjacent events:
\begin{equation}
    \mathcal{M}_t = \{e_k\}_{k=1}^{K}, \qquad
    e_k = \bigl(\mathcal{F}_k,\, c_k,\, \tau_k\bigr),
    \label{eq:episodic_memory}
\end{equation}
where $\tau_k = [t_k^{\mathrm{start}}, t_k^{\mathrm{end}})$ denotes the event interval.
During streaming, raw video segments are detected causally on incoming frames (via PySceneDetect~\cite{castellano_pyscenedetect} adaptive mode) and organized into events under duration constraints.
Each event $e_k$ maintains two complementary representations:
(1) \textbf{Visual Trace} $\mathcal{F}_k = \{(f_i, t_i)\}_{t_i \in \tau_k}$, which stores uniformly sampled frames with their timestamps to preserve detailed visual memory; and
(2) \textbf{Event Caption} $c_k$, generated online to summarize key entities, actions, and scene context in text.
Meanwhile, the latest $L$ frames form the recent perceptual window $\mathcal{R}_t$, accompanied by their overlapping event captions.

\subsection{ReMind: Generative Memory Reasoning}
\label{sec:remind}

In the base ReMind framework, a single frozen VLM $p_{\theta_0}$ executes all three stages in Eq.~\eqref{eq:adaptive_paths} via stage-specific prompts.

\subsubsection{Perceive: See and Route}
\label{sec:routing}\label{sec:percept}

The \ensuremath{\mathsf{Perceive}} stage acts as an attentional gate that shields present-scene perception from unnecessary historical interference.
Conditioned on the query $q$ and the recent window $\mathcal{R}_t$ (with their overlapping event captions), the VLM evaluates whether immediate observations provide sufficient evidence and emits a routing decision in a single pass:
\begin{equation}
    z \sim p_{\theta_0}\bigl(\cdot \mid q, \mathcal{R}_t\bigr), \,
    z \in \bigl\{\routetag{<answer/>},\ \routetag{<recall/>}\bigr\}.
\label{eq:routing}
\end{equation}
If $\mathcal{R}_t$ suffices to resolve $q$ ($z = \routetag{<answer/>}$), the system bypasses historical retrieval and proceeds directly to \ensuremath{\mathsf{Answer}} using $\mathcal{R}_t$ alone; if critical historical details or prior state information are required, it emits \routetag{<recall/>} to invoke memory retrieval and working memory construction.

\subsubsection{Recall: Construct Working Memory}
\label{sec:working_memory}\label{sec:recall}

Activated only when \ensuremath{\mathsf{Perceive}} emits \routetag{<recall/>}, the \ensuremath{\mathsf{Recall}} stage transforms dense historical traces from $\mathcal{M}_t$ into a compact, query-specific multimodal working memory $\mathcal{W}_q$ through the following steps:

\paragraph{Dual-path retrieval.}
During online memory construction, a frozen multimodal embedding model computes feature embeddings $\boldsymbol{z}_k^{\mathrm{text}}$ for event captions $c_k$ and $\boldsymbol{z}_i^{\mathrm{vis}}$ for frames $f_i$, retaining them as retrieval indices in $\mathcal{M}_t$.
When \ensuremath{\mathsf{Recall}} is triggered, we encode the query into $\boldsymbol{z}_q$ and perform text--text and text--image retrieval via cosine similarity:
\begin{equation}
    s_k^{\mathrm{text}} = \cos\bigl(\boldsymbol{z}_q,\, \boldsymbol{z}_k^{\mathrm{text}}\bigr), \qquad
    s_i^{\mathrm{vis}} = \cos\bigl(\boldsymbol{z}_q,\, \boldsymbol{z}_i^{\mathrm{vis}}\bigr),
    \label{eq:retrieval_scores}
\end{equation}
to recall the top-$K_T$ most relevant events and the top-$K_V$ most relevant frames.
The caption path retrieves event-level context, while the visual path provides direct access to appearance details that may be absent from a summary.
We then populate the caption-retrieved events with representative frames (e.g., start and end frames) alongside the directly retrieved frames under a total frame budget $B_{\max}$.
Deduplicating by frame IDs, sorting chronologically, yields the candidate historical frame pool $\mathrm{F}_q$ (paired with relevant event captions).

\paragraph{Query-dependent memory selection.}
Given the query $q$, candidate historical frame pool $\mathrm{F}_q$, and their event captions $C(\mathrm{F}_q)$, the selection step identifies historical evidence relevant to answering the query.
For a frame set $X$, let $E(X)$ denote the smallest set of events covering $X$.
The corresponding event captions are $C(X)=\{c_k\mid e_k\in E(X)\}$, using the event representation defined in Eq.~\eqref{eq:episodic_memory}.
Candidates are evaluated jointly with $C(\mathrm{F}_q)$ to account for their event context.
We express this selection process as
\begin{equation}
    \mathbf{H} = \operatorname{Select}\bigl(q, \mathrm{F}_q, C(\mathrm{F}_q)\bigr), \qquad
    \mathbf{H} \subseteq \mathrm{F}_q,
    \label{eq:construction}
\end{equation}
where $\mathbf{H}$ is the selected historical frame set.
The base ReMind implements this operation with the VLM, generating content descriptions and selection results that identify the retained frames.
ReMind-J and ReMind-JS instead obtain frame-selection decisions directly from Jev, as detailed in the following sections.
Selection applies to historical candidates; recent observations are retained in full.

\begin{figure}[t]
    \centering
    \begingroup
    \setlength{\fboxsep}{5pt}
    \fbox{\begin{minipage}{0.93\columnwidth}
        \footnotesize
        \textbf{Query:} Where did I leave the cup?\\[3pt]
        \textbf{(a) Query-dependent frame selection}\\[3pt]
        \setlength{\tabcolsep}{3pt}
        \setlength{\fboxsep}{3pt}
        \renewcommand{\arraystretch}{1.05}
        \begin{tabular*}{\linewidth}{@{}c@{\extracolsep{\fill}}cc@{}}
            Frame & Content & Select\\\hline
            \fbox{00:05} & Pouring water into the cup. & $\checkmark$\\
            \fbox{00:12} & Cup placed right of microwave. & $\checkmark$\\
            \fbox{00:16} & Leaving the cup on the counter. & $\checkmark$\\
            \fbox{00:31} & Walking into the bedroom. & $\times$\\
            \fbox{00:45} & Picking up a medicine bottle. & $\times$
        \end{tabular*}
    \end{minipage}}\\[2pt]
    {\footnotesize $\downarrow$ Assemble selected evidence with recent observations $\downarrow$}\\[2pt]
    \fbox{\begin{minipage}{0.93\columnwidth}
        \footnotesize
        \textbf{(b) Working memory assembly}\\[2pt]
        \textbf{Event Caption:} The person pours water into a cup, leaves it
        on the counter to the right of the microwave, and exits the kitchen.\par\vspace{2pt}
        {\centering
        \setlength{\tabcolsep}{7pt}
        \setlength{\fboxsep}{3pt}
        \renewcommand{\arraystretch}{1.05}
        \begin{tabular}{@{}c|c@{}}
            \fbox{\strut 00:05}\;\fbox{\strut 00:12}\;\fbox{\strut 00:16} &
            \fbox{\strut 00:55}\quad\fbox{\strut 00:56}\\[2pt]
            Selected Historical Frames & Recent Frames
        \end{tabular}\par}
    \end{minipage}}
    \endgroup
    \caption{Query-dependent working memory construction.
    (a) Select historical frames that support the cup-location query.
    (b) Assemble the selected frames and their event caption with recent observations
    into the working memory used for answering.}
    \label{fig:vwm_example}
\end{figure}

\paragraph{Working memory assembly.}
The selected historical frames $\mathbf{H}$, their event captions $C(\mathbf{H})$, and recent observations $\mathcal{R}_t$ form the working memory:
\begin{equation}
    \mathcal{W}_q = \operatorname{Assemble}\bigl(\mathbf{H}, C(\mathbf{H}), \mathcal{R}_t\bigr).
    \label{eq:working_memory}
\end{equation}
The system retrieves the original images by frame IDs, removes duplicates, and orders them chronologically, preserving their timestamps and associating the selected history with its Event Captions.
The resulting working memory pairs visual evidence with event-level textual summary while retaining the current perceptual window (Figure~\ref{fig:vwm_example}(b)).
This text--visual context is supplied to $\mathsf{Answer}$ together with the query.
All three variants use this assembly process.
Frame IDs link selection decisions to the original images, supplied through the VLM's native visual input interface alongside event semantics and temporal information.

\subsubsection{Answer: Evidence-Grounded Answering}
\label{sec:answer}

The shared answer model generates a response conditioned on the evidence supplied by each path:
\begin{equation}
    \hat{a} \sim
    \begin{cases}
        p_{\theta_0}(\cdot \mid q, \mathcal{R}_t), & \text{\routetag{<answer/>} },\\
        p_{\theta_0}(\cdot \mid q, \mathcal{W}_q), & \text{\routetag{<recall/>} }.
    \end{cases}
    \label{eq:answer}
\end{equation}

\subsection{ReMind-J: Decouple Decision and Answering}
\label{sec:remind_j}

ReMind-J replaces generative routing in $\mathsf{Perceive}$ and frame selection in $\mathsf{Recall}$ with Jev-style decisions~\cite{almeida2026jev}, while retaining the VLM for $\mathsf{Answer}$.
A decision head reads backbone representations and returns probabilities over specified alternatives in a forward pass.
We use Jev-Vision~\cite{seanliu_jevvision} for Qwen3-VL and Valen~\cite{valen2026} for Qwen3.5.
We denote their categorical and binary readouts as $\operatorname{head}_{\mathrm{Choice}}$ and $\operatorname{head}_{\mathrm{NoUL}}$, respectively.

\paragraph{Query routing.}
Given $q$ and $\mathcal{R}_t$, the Choice head scores the two routing options:
\begin{equation}
    \boldsymbol{p}_{\mathrm{P}}
    = \operatorname{softmax}\!\left(
    \operatorname{head}_{\mathrm{Choice}}(\boldsymbol{h}^{\mathrm{P}})/T_{\mathrm{P}}
    \right),
    \label{eq:jev_routing}
\end{equation}
where $\boldsymbol{h}^{\mathrm{P}}$ denotes the routing and option representations, and $T_{\mathrm{P}}$ is a temperature.
The selected option determines whether to take the \routetag{<answer/>} or \routetag{<recall/>} path.

\paragraph{Parallel frame selection.}
For the \routetag{<recall/>} path, we form one shared context containing $q$, candidate frames $\mathrm{F}_q$, and their event captions $C(\mathrm{F}_q)$.
Each candidate is associated with a NoUL judgment asking whether it provides evidence for answering $q$.
All judgments are evaluated in parallel in one backbone forward pass over this shared context:
\begin{equation}
\begin{split}
    p_i &= \operatorname{head}_{\mathrm{NoUL}}(\boldsymbol{h}_i^{\mathrm{R}}),\\
    \mathbf{H} &= \{f_i\in\mathrm{F}_q : p_i\geq\tau_{\mathrm{R}}\},
\end{split}
    \label{eq:jev_selection}
\end{equation}
where $\boldsymbol{h}_i^{\mathrm{R}}$ is the readout representation for frame $f_i$, $p_i$ is its retention probability, and $\tau_{\mathrm{R}}$ is the selection threshold.
The retained frames enter the same working memory assembly and answer stages as in ReMind.

\subsection{ReMind-JS: Supervised Task Adaptation}
\label{sec:remind_js}\label{sec:sft}

ReMind-JS fine-tunes the VLM for answering and Jev for decision-making separately.
Task supervision targets query routing and answer generation, while a consistency objective preserves the pretrained Jev model's frame-selection behavior during routing adaptation.
QA examples are divided by evidence location: recent-evidence questions are supported within $\mathcal{R}_t$, while memory-dependent questions require earlier observations.

\paragraph{Answer supervision.}
The answer model receives the query with recent frames for recent-evidence QA, or with working memory prepared by the frozen model for memory-dependent QA.
These inputs include timestamps and event captions; working memories remain fixed during training.
Let $u$ denote the input, $a$ the target answer including the end-of-sequence token, and $\boldsymbol{p}_{\mathrm{ans}}$ the teacher-forced token predictions conditioned on $u$ and preceding answer tokens.
We fine-tune the answer model with
\begin{equation}
    \mathcal{L}_{\mathrm{ans}}
    = \mathbb{E}_{\mathcal{D}_{\mathrm{ans}}}\!\left[
    \operatorname{CE}(a,\boldsymbol{p}_{\mathrm{ans}})\right].
    \label{eq:stage_losses}
\end{equation}
Here, cross-entropy is averaged over target answer tokens, and the expectation weights QA examples equally.

\paragraph{Routing supervision and selection preservation.}
Routing examples use $(q,\mathcal{R}_t)$ as input, with hard targets \routetag{<answer/>} and \routetag{<recall/>} for the two QA types.
To prevent routing fine-tuning from degrading frame selection, we mix routing examples with selection contexts and preserve the original Jev model's judgments on those contexts.
A frozen copy of the original pretrained Jev model supplies its own frame-selection probabilities as fixed consistency targets.
These targets retain existing selection behavior rather than introduce task-annotated frame-selection supervision.
For target decision probabilities $\boldsymbol{y}$ and predictions $\boldsymbol{p}_{\mathrm{dec}}$, we optimize
\begin{equation}
    \mathcal{L}_{\mathrm{dec}}
    =\mathbb{E}_{\mathcal{D}_{\mathrm{dec}}}\!\left[
    \operatorname{CE}(\boldsymbol{y},\boldsymbol{p}_{\mathrm{dec}})
    +\lambda_{\mathrm{B}}\|\boldsymbol{p}_{\mathrm{dec}}-\boldsymbol{y}\|_2^2
    \right],
    \label{eq:decision_training}
\end{equation}
where $\lambda_{\mathrm{B}}=0.1$ and predictions use unscaled training logits.
Here, $\boldsymbol{y}$ contains hard labels for routing and frozen Jev probabilities for selection, so the selection terms act as a behavior-preservation regularizer during routing SFT.
The expectation weights QA examples equally and averages judgments within each example.

\paragraph{Fine-tuning setup.}
The VLM is adapted through a LoRA adapter with its base parameters frozen, while Jev is fully fine-tuned from its pretrained checkpoint.
The two models are optimized independently with $\mathcal{L}_{\mathrm{ans}}$ and $\mathcal{L}_{\mathrm{dec}}$, respectively; answer gradients do not pass through frame selection.

\section{Experiments}
\label{sec:experiments}

\begin{table*}[t]
    \centering
    \captionsetup{font=scriptsize,skip=4pt}
    \caption{\textbf{Comparison on OVO-Bench.}
    We report accuracy (\%) on the six Real-Time Visual Perception tasks and three Backward Tracing tasks.
    Each category Avg.\ is the macro-average of its tasks; Overall is the mean of the two category averages.
    Literature baseline averages are recomputed from task scores at their published precision.
    $\dagger$ denotes self-implemented results.
    Method-name cells shaded {\setlength{\fboxsep}{1pt}\colorbox{trainingfree}{green}} and {\setlength{\fboxsep}{1pt}\colorbox{trainingbased}{blue}} indicate methods without and with task-specific training, respectively.
    Within each backbone block, \textbf{bold} and \underline{underlined} values mark the best accuracy overall and among training-free methods (green rows), respectively.}
    \label{tab:main_results}
    \label{tab:ovobench}
    \fontsize{7}{8}\selectfont
    \setlength{\tabcolsep}{0pt}
    \setlength{\ovostatwidth}{\dimexpr(\textwidth-105pt)/12\relax}
    \renewcommand{\arraystretch}{1.03}
    \begin{lrbox}{\ovotablebox}
    \begin{tabular}{@{}p{73pt}>{\centering\arraybackslash}p{32pt}*{12}{>{\centering\arraybackslash}p{\ovostatwidth}}@{}}
        \toprule
        \multirow{2}{*}{Method} & \multirow{2}{*}{Frames} & \multicolumn{7}{c}{Real-Time Visual Perception} & \multicolumn{4}{c}{Backward Tracing} & \multirow{2}{*}{Overall} \\
        \cmidrule(lr){3-9} \cmidrule(lr){10-13}
        & & OCR & ACR & ATR & STU & FPD & OJR & Avg. & EPM & ASI & HLD & Avg. & \\
        \midrule
        Gemini 1.5 Pro & 1\,fps & 85.91 & 66.97 & 79.31 & 58.43 & 63.37 & 61.96 & 69.33 & 58.59 & 76.35 & 52.64 & 62.53 & 65.93 \\
        GPT-4o & 64 & 69.80 & 64.22 & 71.55 & 51.12 & 70.30 & 59.78 & 64.46 & 57.91 & 75.68 & 48.66 & 60.75 & 62.61 \\
        LLaVA-OneVision-7B & 64 / 32 & 66.44 & 57.80 & 73.28 & 53.37 & 71.29 & 61.96 & 64.02 & 54.21 & 55.41 & 21.51 & 43.71 & 53.87 \\
        InternVL2-8B & 64 / 16 & 67.10 & 60.60 & 63.80 & 46.10 & 68.30 & 56.50 & 60.40 & 48.20 & 57.40 & 24.70 & 43.43 & 51.92 \\
        \tbmethod{Flash-VStream} & 1\,fps & 24.16 & 29.36 & 28.45 & 33.71 & 25.74 & 28.80 & 28.37 & 39.06 & 37.16 & 5.91 & 27.38 & 27.87 \\
        \tbmethod{Dispider} & 1\,fps & 57.72 & 49.54 & 62.07 & 44.94 & 61.39 & 51.63 & 54.55 & 48.48 & 55.41 & 4.30 & 36.06 & 45.31 \\
        \tbmethod{StreamForest} & 1\,fps & 68.46 & 53.21 & 71.55 & 47.75 & 65.35 & 60.87 & 61.20 & 58.92 & 64.86 & 32.26 & 52.01 & 56.61 \\
        \midrule
        Qwen2.5-VL-7B & 1\,fps & 67.79 & 55.05 & 67.24 & 42.13 & 66.34 & 60.87 & 59.90 & 51.52 & 58.78 & 23.66 & 44.65 & 52.28 \\
        \tfmethod{+ SimpleStream$^{\dagger}$} & 4 & \underline{\textbf{92.62}} & 79.82 & \underline{\textbf{80.17}} & \underline{\textbf{67.42}} & 72.28 & \underline{\textbf{80.98}} & \underline{\textbf{78.88}} & 52.19 & 56.76 & 30.65 & 46.53 & 62.70 \\
        \tfmethod{+ HERMES (4K)} & 1\,fps & 85.23 & 64.22 & 71.55 & 53.37 & \underline{\textbf{74.26}} & 65.22 & 68.98 & 48.48 & \underline{\textbf{62.16}} & 37.63 & 49.42 & 59.20 \\
        \tfmethod{+ OASIS} & -- & 85.23 & 72.48 & 66.38 & 52.25 & 67.33 & 64.67 & 68.06 & 51.85 & 58.78 & 48.92 & 53.18 & 60.62 \\
        \tbmethod{+ TimeChat-Online} & 1\,fps & 75.20 & 46.80 & 70.70 & 47.80 & 69.30 & 61.40 & 61.87 & \textbf{55.90} & 59.50 & 9.70 & 41.70 & 51.78 \\
        \tbmethod{+ Streamo} & 1\,fps & 79.19 & 57.80 & 75.00 & 49.44 & 64.36 & 70.11 & 65.98 & 54.55 & 52.03 & 31.72 & 46.10 & 56.04 \\
        \tfmethod{+ ReMind} & 1\,fps & 89.26 & \underline{\textbf{82.57}} & 74.14 & 58.99 & 73.27 & 76.63 & 75.81 & \underline{52.53} & 52.70 & \underline{\textbf{61.83}} & \underline{\textbf{55.69}} & \underline{\textbf{65.75}} \\

        \midrule
        Qwen3-VL-8B & 1\,fps & 75.17 & 60.55 & 66.38 & 53.93 & 66.34 & 57.07 & 63.24 & 52.53 & 67.57 & 10.22 & 43.44 & 53.34 \\
        \tfmethod{+ SimpleStream$^{\dagger}$} & 4 & 91.95 & 83.49 & \underline{\textbf{81.03}} & 70.22 & \underline{74.26} & \underline{80.43} & \underline{80.23} & 51.85 & 56.76 & 42.47 & 50.36 & 65.30 \\
        \tfmethod{+ HERMES (4K)} & 2\,fps & 87.92 & 74.31 & 79.31 & 56.18 & 70.30 & 71.74 & 73.29 & 55.56 & \underline{67.57} & 24.73 & 49.29 & 61.29 \\
        \tfmethod{+ OASIS} & -- & 91.95 & 80.73 & \underline{\textbf{81.03}} & 67.42 & 67.33 & 79.89 & 78.06 & \underline{61.95} & 60.14 & 47.31 & 56.47 & 67.26 \\
        \tbmethod{+ AURA} & -- & 89.9 & 79.8 & 80.2 & 70.2 & 77.2 & 81.5 & 79.80 & 54.9 & \textbf{67.6} & 58.6 & 60.37 & 70.08 \\
        \tfmethod{+ ReMind} & 1\,fps & 89.93 & 85.32 & \underline{\textbf{81.03}} & 68.54 & \underline{74.26} & 77.17 & 79.38 & 54.21 & 65.54 & \underline{63.44} & \underline{61.06} & 70.22 \\
        \tfmethod{+ ReMind-J} & 1\,fps & \underline{\textbf{92.62}} & \underline{\textbf{87.16}} & 77.59 & \underline{\textbf{70.79}} & 73.27 & 77.72 & 79.86 & 57.91 & 61.49 & 62.90 & 60.77 & \underline{70.31} \\
        \tbmethod{+ ReMind-JS} & 1\,fps & 91.28 & 85.32 & \textbf{81.03} & 70.22 & \textbf{80.20} & \textbf{81.52} & \textbf{81.60} & \textbf{62.29} & 65.54 & \textbf{98.39} & \textbf{75.41} & \textbf{78.50} \\
        \midrule
        Qwen3.5-9B & 1\,fps & 83.9 & 62.4 & 70.7 & 46.1 & 76.2 & 70.6 & 68.32 & 61.6 & 62.8 & 59.1 & 61.17 & 64.74 \\
        \tfmethod{+ ReMind} & 1\,fps & 90.60 & 82.57 & 76.72 & 71.91 & 74.26 & \underline{80.43} & 79.42 & 61.95 & 61.49 & \underline{66.67} & \underline{63.37} & \underline{71.39} \\
        \tfmethod{+ ReMind-J} & 1\,fps & \underline{\textbf{95.30}} & \underline{85.32} & \underline{81.90} & \underline{\textbf{72.47}} & \underline{78.22} & 77.17 & \underline{81.73} & \underline{63.97} & \underline{66.89} & 51.08 & 60.65 & 71.19 \\
        \tbmethod{+ ReMind-JS} & 1\,fps & 93.96 & \textbf{86.24} & \textbf{85.34} & 67.98 & \textbf{81.19} & \textbf{85.33} & \textbf{83.34} & \textbf{64.98} & \textbf{72.30} & \textbf{94.62} & \textbf{77.30} & \textbf{80.32} \\
        \bottomrule
    \end{tabular}
    \end{lrbox}
    \newcommand{\ovodivider}[1]{\rlap{\hspace{\dimexpr#1-0.15pt\relax}\raisebox{-\dp\ovotablebox}[0pt][0pt]{\rule{0.3pt}{\dimexpr\ht\ovotablebox+\dp\ovotablebox\relax}}}}
    \usebox{\ovotablebox}%
    \llap{\makebox[\wd\ovotablebox][l]{%
        \ovodivider{105pt}%
        \ovodivider{105pt+6\ovostatwidth}%
        \ovodivider{105pt+7\ovostatwidth}%
        \ovodivider{105pt+10\ovostatwidth}%
        \ovodivider{105pt+11\ovostatwidth}%
    }}
\end{table*}

\begin{table}[t]
    \centering
    \captionsetup{font=scriptsize,skip=4pt}
    \caption{\textbf{Comparison on StreamingBench.}
    We report accuracy (\%) on Real-Time, Anomaly Context Understanding (ACU), Misleading Context Understanding (MCU), and Sequential Question Answering (SQA).
    A dash indicates an unreported frame setting.
    Method-name colors follow Table~\ref{tab:ovobench}. Within each backbone block, \textbf{bold} marks the highest accuracy in each column.}
    \label{tab:cross_benchmark}
    \label{tab:streamingbench}
    \fontsize{7}{8}\selectfont
    \setlength{\tabcolsep}{2pt}
    \renewcommand{\arraystretch}{1.03}
    \begin{tabular*}{\columnwidth}{@{\extracolsep{\fill}}lc*{4}{c}@{}}
        \toprule
        Method & Frames & Real-Time & ACU & MCU & SQA \\
        \midrule
        Gemini 1.5 Pro & 1\,fps & 75.69 & 51.41 & 40.73 & 54.80 \\
        GPT-4o & 64 & 73.28 & 41.20 & 38.40 & 32.80 \\
        LLaVA-OneVision-7B & 32 & 71.12 & 35.60 & 36.00 & 27.27 \\
        InternVL2-8B & 16 & 63.72 & 32.00 & 31.20 & 32.32 \\
        \midrule
        Qwen2.5-VL-7B & 1\,fps & 73.31 & \textbf{59.20} & 45.20 & \textbf{50.00} \\
        \tfmethod{+ OASIS} & -- & 70.59 & 38.80 & 36.00 & 46.00 \\
        \tfmethod{+ ReMind} & 1\,fps & \textbf{77.86} & 54.80 & \textbf{54.00} & \textbf{50.00} \\
        \midrule
        Qwen3-VL-8B & 1\,fps & 72.80 & 40.00 & 31.60 & 34.40 \\
        \tfmethod{+ OASIS} & -- & 78.22 & 42.74 & 49.60 & 48.40 \\
        \tfmethod{+ ReMind} & 1\,fps & 82.44 & 52.40 & 58.40 & 54.40 \\
        \tfmethod{+ ReMind-J} & 1\,fps & 83.36 & \textbf{56.00} & 50.80 & \textbf{60.00} \\
        \tbmethod{+ ReMind-JS} & 1\,fps & \textbf{83.44} & 47.20 & \textbf{70.00} & 58.80 \\
        \midrule
        Qwen3.5-9B & 1\,fps & 81.9 & 47.60 & 36.00 & 48.40 \\
        \tfmethod{+ ReMind} & 1\,fps & 85.64 & \textbf{68.40} & 69.20 & 58.40 \\
        \tfmethod{+ ReMind-J} & 1\,fps & 85.36 & 62.80 & 67.60 & \textbf{61.20} \\
        \tbmethod{+ ReMind-JS} & 1\,fps & \textbf{85.92} & 50.40 & \textbf{76.80} & 56.80 \\
        \bottomrule
    \end{tabular*}
\end{table}

\subsection{Experimental Setup}
\label{sec:experimental_setup}

\paragraph{Benchmarks and metrics.}
We evaluate streaming video understanding on OVO-Bench~\cite{niu2025ovobench} and StreamingBench~\cite{lin2024streamingbench}, and offline video QA on MVBench, EgoSchema~\cite{mangalam2023egoschema}, and NExT-QA.
On OVO-Bench, we use 1,468 questions from six Real-Time Visual Perception and three Backward Tracing tasks, reporting task accuracies, category macro-averages, and their equally weighted mean (Overall).
On StreamingBench, we report Real-Time, Anomaly Context Understanding (ACU), Misleading Context Understanding (MCU), and Sequential Question Answering (SQA) accuracy.

\paragraph{Backbones and baselines.}
We evaluate ReMind on Qwen2.5-VL-7B, Qwen3-VL-8B, and Qwen3.5-9B, and ReMind-J and ReMind-JS on the latter two.
Comparisons include proprietary and open-weight VLMs, training-free memory methods (SimpleStream~\cite{shen2026simplestream}, HERMES~\cite{zhang2026hermes}, OASIS~\cite{liang2026oasis}), and trained streaming models listed in Tables~\ref{tab:ovobench} and~\ref{tab:cross_benchmark}.
The self-implemented SimpleStream baseline uses the four most recent frames.
Published comparisons retain their reported frame budgets and sampling rates, as listed in the tables; OVO-Bench category averages are recomputed from available task scores.
For offline and efficiency experiments, the Qwen3-VL-8B baseline uses the same visual retriever as ReMind to retrieve 24 frames, without an additional recent-frame window.
Offline evaluation makes the full video available and always invokes $\mathsf{Recall}$ for ReMind variants.

\paragraph{Implementation details.}
We sample videos at 1\,fps and use PySceneDetect~\cite{castellano_pyscenedetect} for event segmentation.
The decision modules are Jev-Vision~\cite{seanliu_jevvision} for Qwen3-VL-8B and Valen~\cite{valen2026} for Qwen3.5-9B.
ReMind-JS fully fine-tunes the decision model and trains a LoRA adapter for the answering VLM, whose base weights remain frozen.
We train on 10,000 QA examples, evenly split between recent-evidence and memory-dependent questions, using a shared answering prompt.
Targets are answer letters for multiple-choice QA and answer text for open-ended QA, including the end token.
We use LoRA rank 16, $\alpha=32$, dropout 0.05, and AdamW with weight decay $10^{-4}$.
Training runs for one epoch at global batch size 32, with 5\% warmup and cosine learning-rate decay from $10^{-4}$ to $10^{-5}$.
Efficiency measurements use an A800 80GB GPU with batch size 1.
Latency includes query encoding and VLM/Jev calls; token counts cover the executed pipeline, and peak GPU memory includes all resident modules.
We average costs over questions and additionally report latency by Real-Time and Backward category.

\subsection{Main Results}
\label{sec:main_results}
\label{sec:streaming_results}

\begin{table}[t]
    \centering
    \captionsetup{font=scriptsize,skip=4pt}
    \caption{\textbf{Performance on offline video benchmarks with Qwen3-VL-8B.}
    Videos are sampled at 1\,fps. The Qwen3-VL-8B baseline uses 24-frame RAG; ReMind-J and ReMind-JS always invoke $\mathsf{Recall}$.
    We report accuracy (\%); the highest accuracy in each column is in bold.
    Method-name colors follow Table~\ref{tab:ovobench}.}
    \label{tab:offline}
    \fontsize{8}{9}\selectfont
    \setlength{\tabcolsep}{4pt}
    \renewcommand{\arraystretch}{1.08}
    \begin{tabular*}{\columnwidth}{@{\extracolsep{\fill}}lcccc@{}}
        \toprule
        Method & Frames & MVBench & EgoSchema & NExT-QA \\
        \midrule
        Qwen3-VL-8B & 1\,fps & 65.35 & \textbf{71.97} & 81.97 \\
        \tfmethod{+ ReMind-J} & 1\,fps & 60.70 & 71.00 & 80.02 \\
        \tbmethod{+ ReMind-JS} & 1\,fps & \textbf{65.78} & 71.36 & \textbf{82.89} \\
        \bottomrule
    \end{tabular*}
\end{table}

\paragraph{OVO-Bench.}
In Table~\ref{tab:ovobench}, training-free ReMind reaches 65.75\%, 70.22\%, and 71.39\% Overall accuracy across the three backbones, exceeding their baselines by 13.47, 16.88, and 6.65 points.
On Qwen3-VL-8B, it improves Backward Tracing over SimpleStream from 50.36\% to 61.06\% while retaining comparable Real-Time accuracy (79.38\% vs.\ 80.23\%), supporting selective access to history.
The two training-free variants, ReMind and ReMind-J, also raise Hallucination Detection (HLD) accuracy to 63.44\% and 62.90\%, compared with 10.22\% for the backbone and 47.31\% for OASIS.
These gains support screening recalled evidence to reduce hallucination-related errors, with selection isolated in Section~\ref{sec:ablation}.
ReMind-J stays within 0.20 points of ReMind in Overall accuracy on both Qwen3 backbones, despite task-level variation.
ReMind-JS further reaches 78.50\% and 80.32\% Overall accuracy, demonstrating the benefit of routing and answer adaptation.

\paragraph{StreamingBench.}
Table~\ref{tab:cross_benchmark} shows that ReMind improves Real-Time accuracy over all three backbones and outperforms OASIS on all four Qwen3-VL-8B subsets.
ReMind-JS achieves the highest Real-Time/MCU scores within the two Qwen3 backbone blocks: 83.44\%/70.00\% and 85.92\%/76.80\%, respectively.
The MCU gains support robustness to misleading context through selective evidence use.
Training-free variants retain the best ACU and SQA scores within these blocks, with ReMind-J reaching 60.00\% and 61.20\% on SQA.

\paragraph{Offline benchmarks.}
\label{sec:offline_results}
Table~\ref{tab:offline} tests the recall-and-answer pipeline with Qwen3-VL-8B under the always-recall setting.
ReMind-J falls below 24-frame RAG on all three benchmarks.
ReMind-JS improves over ReMind-J throughout, reaching 65.78\%, 71.36\%, and 82.89\% on MVBench, EgoSchema, and NExT-QA.
It exceeds RAG by 0.43 and 0.92 points on MVBench and NExT-QA and remains 0.61 points lower on EgoSchema, showing that the adapted pipeline also supports offline QA.

\subsection{Efficiency Analysis}
\label{sec:efficiency}

\begin{figure}[!htb]
    \centering
    \includegraphics[width=\linewidth]{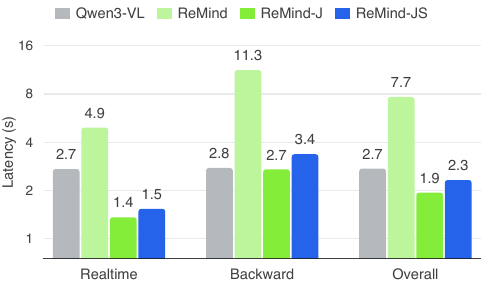}
    \caption{Mean answer latency on OVO-Bench with Qwen3-VL-8B. The Qwen3-VL bar denotes 24-frame RAG. Overall averages all questions; the vertical axis is logarithmic. Lower is better.}
    \label{fig:efficiency_latency}
\end{figure}

\paragraph{Answer latency.}
Figure~\ref{fig:efficiency_latency} shows the cost of generative decisions: ReMind takes 4.9\,s on Real-Time and 11.3\,s on Backward Tracing, compared with 2.7\,s and 2.8\,s for 24-frame RAG.
Jev reduces these to 1.4\,s and 2.7\,s in ReMind-J.
Fast decisions and routing recent-evidence queries directly to $\mathsf{Answer}$ bring its mean answer latency to 1.94\,s, $4.0\times$ faster than ReMind and 29.2\% below RAG.
ReMind-JS also remains faster than RAG at 2.33\,s.

\begin{table}[!htb]
    \centering
    \captionsetup{font=scriptsize,skip=4pt}
    \caption{\textbf{Accuracy and efficiency on OVO-Bench with Qwen3-VL-8B.}
    The baseline uses 24-frame RAG without a recent perceptual window.
    Acc.\ uses the Overall metric defined in Table~\ref{tab:ovobench}.
    Answer latency and token counts are per-question means across the online pipeline, including query encoding and VLM/Jev calls; input tokens are in thousands and output tokens are unscaled.
    Measurements use an A800 80GB GPU (batch size 1); peak memory covers all resident modules in decimal GB.}
    \label{tab:efficiency}
    \fontsize{7}{8}\selectfont
    \setlength{\tabcolsep}{3pt}
    \renewcommand{\arraystretch}{1.03}
    \begin{tabular}{@{}lccccc@{}}
        \toprule
        \multirow{2}{*}{Method} & \shortstack{Latency} & In. Tokens & Out. Tokens & Peak Mem. & Acc. \\
        & (s) $\downarrow$ & (k) $\downarrow$ & $\downarrow$ & (GB) $\downarrow$ & (\%) $\uparrow$ \\
        \midrule
        Qwen3-VL-8B & 2.74 & 11.32 & 7.64 & 29.19 & 63.03 \\
        \tfmethod{+ ReMind} & 7.67 & 7.81 & 151.53 & 30.85 & 70.22 \\
        \tfmethod{+ ReMind-J} & 1.94 & 6.60 & 7.80 & 29.65 & 70.31 \\
        \tbmethod{+ ReMind-JS} & 2.33 & 8.39 & 2.00 & 32.00 & 78.50 \\
        \bottomrule
    \end{tabular}
\end{table}

\paragraph{Accuracy and resource usage.}
Table~\ref{tab:efficiency} shows that ReMind validates the workflow by improving accuracy from 63.03\% to 70.22\%, but generates 151.53 output tokens per question versus 7.64 for RAG.
ReMind-J reduces this to 7.80 tokens while retaining 70.31\% accuracy, explaining the need for direct Jev decisions.
Its input tokens decrease from RAG's 11.32k to 6.60k, with similar peak memory (29.65 vs.\ 29.19\,GB).
ReMind-JS reaches 78.50\% accuracy with 2.00 output tokens and 32.00\,GB peak memory, preserving a substantial performance advantage at lower mean answer latency than RAG.

\subsection{Ablation Study}
\label{sec:ablation}

\begin{table}[t]
    \centering
    \captionsetup{font=scriptsize,skip=4pt}
    \caption{\textbf{Ablation study on OVO-Bench with Qwen3-VL-8B.}
    The blocks evaluate routing/selection and task adaptation, respectively.
    Jev SFT fully fine-tunes Jev with routing labels and frozen selection targets; QA SFT trains the answer LoRA.
    Accuracy (\%) follows Table~\ref{tab:ovobench}; answer latency is the per-question mean in seconds.
    Bold marks the highest accuracy and lowest latency within each block.}
    \label{tab:ablation}
    \fontsize{7}{8}\selectfont
    \setlength{\tabcolsep}{2pt}
    \renewcommand{\arraystretch}{1.08}
    \begin{tabular*}{\columnwidth}{@{\extracolsep{\fill}}lcccc@{}}
        \toprule
        Variant & Real-Time $\uparrow$ & Backward $\uparrow$ & Overall $\uparrow$ & \shortstack{Latency (s) $\downarrow$} \\
        \midrule
        \tfmethod{Recent Only} & 79.73 & 57.90 & 68.82 & \textbf{0.714} \\
        \tfmethod{Always Recall} & 75.92 & \textbf{61.45} & 68.68 & 3.894 \\
        \tfmethod{w/o Selection} & \textbf{80.41} & 59.09 & 69.75 & 1.707 \\
        \tfmethod{ReMind-J (Full)} & 79.86 & 60.77 & \textbf{70.31} & 1.940 \\
        \midrule
        \tbmethod{+ Jev SFT Only} & 80.44 & 60.10 & 70.27 & 2.358 \\
        \tbmethod{+ QA SFT Only} & 81.45 & 74.39 & 77.92 & \textbf{1.902} \\
        \tbmethod{ReMind-JS (Full)} & \textbf{81.60} & \textbf{75.41} & \textbf{78.50} & 2.325 \\
        \bottomrule
    \end{tabular*}
\end{table}

\paragraph{Routing and selection.}
Table~\ref{tab:ablation} ablates ReMind-J on OVO-Bench with Qwen3-VL-8B.
Recent Only always takes the direct path, Always Recall invokes historical retrieval for every question, and w/o Selection retains the retrieved candidate pool without further filtering.
Recent Only reaches 79.73\% Real-Time but 57.90\% Backward accuracy; Always Recall raises Backward to 61.45\% while lowering Real-Time to 75.92\%.
Adaptive routing balances the two at 79.86\%/60.77\% and halves answer latency relative to Always Recall (1.940 vs.\ 3.894\,s).
Removing selection feeds all retrieved candidates into working memory, reducing Backward accuracy to 59.09\% and Overall to 69.75\%, versus 70.31\% for the full system.
This isolates the benefit of post-retrieval screening, at an additional 0.233\,s.

\paragraph{Task adaptation.}
Jev SFT Only combines routing supervision with frozen Jev selection targets that preserve filtering capability; its Overall accuracy remains close to ReMind-J (70.27\% vs.\ 70.31\%).
QA SFT Only provides most of the gain, reaching 77.92\% Overall.
Combining both in ReMind-JS further improves Overall to 78.50\% and Backward accuracy from 74.39\% to 75.41\%, with answer latency increasing from 1.902 to 2.325\,s.

\section{Conclusion}
\label{sec:conclusion}
We presented ReMind, a selective memory access framework that controls whether to recall history and which historical observations enter the working memory used for streaming video understanding.
By combining selected historical evidence with intact recent observations, ReMind supports historical reasoning while limiting interference with current perception.
ReMind-J makes this workflow efficient through direct routing decisions and parallel frame selection, and ReMind-JS further improves performance through task adaptation.
Experiments across multiple VLM backbones and streaming benchmarks demonstrate the effectiveness of this design, while ablations show the complementary benefits of adaptive routing and post-retrieval selection.

\section*{LLM Usage Statement}
Large language models were used for writing assistance, code development, and experiment support. Specifically, we used an LLM-based coding assistant (Qoder) to polish the manuscript text, verify and format the bibliography against public sources, assist with implementing and debugging code, and support running experiments and organizing results. All research ideas, method design, and experimental decisions were conceived by the authors. The authors reviewed and validated all LLM-assisted text, code, and results, and take full responsibility for the content of this paper.

\clearpage
\appendix
\twocolumn[{%
    \pdfbookmark[0]{Supplementary Materials}{appendices}%
    \centering
    \Large
    \textbf{\thetitle}\\
    \vspace{0.5em}Supplementary Materials\\
    \vspace{1.0em}
}]
\begin{figure*}[t]
    \centering
    \includegraphics[width=\textwidth]{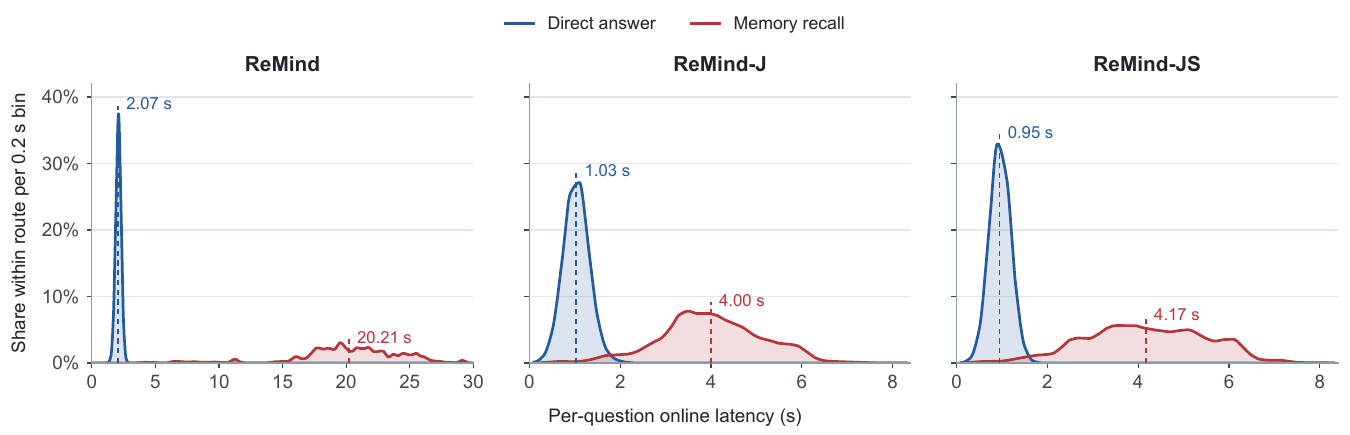}
    \caption{Route-wise online answer latency distributions on OVO-Bench with Qwen3-VL-8B across ReMind, ReMind-J, and ReMind-JS.}
    \label{fig:suppl-latency-dist}
\end{figure*}

\section{Further Implementation Details}
\label{sec:suppl-method}

\subsection{Training Data}
To construct the routing and Realtime answering data using the model itself while improving training stability and filtering out noisy or ambiguous examples, we perform two-sided rejection sampling with the frozen Qwen3-VL-8B~\cite{bai2025qwen3vl} ReMind pipeline on each question's causally visible video prefix.
Specifically, a Realtime candidate is retained only if the frozen model receives the recent context alone, chooses to answer directly, and answers correctly (2,183 retained from 5,180 candidates).
A Backward candidate is retained only if the frozen model requests historical memory (\routetag{<recall/>}) and answers correctly after reading the history-augmented context, without ground-truth evidence hints (2,023 retained from 6,516 candidates).
Answer correctness is verified by exact option matching for multiple-choice questions and normalized exact matching for open-ended questions.

\paragraph{Jev decisions.}
Jev decision training combines two subsets totaling 5,206 records: 4,206 routing examples for Choice-head SFT and 1,000 self-generated frame-selection examples for preserving NoUL-head capability.
The 4,206 routing examples come from the rejection sampling above: 2,183 Realtime examples from ActivityNet~\cite{caba2015activitynet}, QVHighlights~\cite{lei2021qvhighlights}, and LLaVA-Video~\cite{zhang2025llavavideo} annotations in Streamo~\cite{xia2026streamo} (labeled \routetag{<answer/>}), and 2,023 Backward examples from Grounded-VideoQA~\cite{wang2025groundedvideollm}, DeVE-QA~\cite{qin2025deveqa}, and the GroundVQA~\cite{di2024groundvqa} release of QaEgo4D~\cite{barmann2022qaego4d} (labeled \routetag{<recall/>}).
Each routing input uses up to four recent frames with timestamps and corresponding event captions.
To prevent the NoUL head's frame-selection capability from degrading during Choice-head routing SFT, we mix in 1,000 historical QA contexts whose frame-selection targets (retention probabilities over 19,584 candidate-frame judgments) are generated by the frozen pretrained Jev~\cite{almeida2026jev} model itself.

\paragraph{Answer generation.}
Both backbones use the same 10,000 QA IDs.
For Realtime, we reuse 2,000 accepted routing examples and add 3,000 more that pass the same Realtime rejection filter, using up to four recent frames per question.
For Backward, we use 4,500 questions from the same source pools as Backward routing and mix in 500 Hallucination Detection (HLD)-style abstention questions constructed from cross-video mismatches (using videos from TimeLens-100K~\cite{zhang2025timelens}) to preserve the model's original anti-hallucination capability.
The Backward input contains the historical frames selected by frozen Jev and all recent frames, with timestamps and event captions.
We supervise one option letter for multiple-choice questions or answer text for open-ended questions, followed by EOS.

\subsection{Supervised Fine-Tuning}
While training-free ReMind is evaluated across Qwen2.5-VL-7B~\cite{bai2025qwen25vl}, Qwen3-VL-8B~\cite{bai2025qwen3vl}, and Qwen3.5-9B~\cite{qwen2026qwen35}, we perform supervised fine-tuning (ReMind-JS) on Qwen3-VL-8B and Qwen3.5-9B.
For decision training, we initialize from Jev-Vision-V9~\cite{seanliu_jevvision} for Qwen3-VL-8B and Valen-Decision-1.5-9B~\cite{valen2026} for Qwen3.5-9B.
We update all trainable decision-module parameters of Jev, comprising its language-side adapter, the Choice and NoUL heads, and the visual-merger adaptation, while keeping the underlying base VLM weights frozen.
The decision objective combines cross-entropy with a Brier loss weighted by $0.1$.
After warmup, we use a constant learning rate of $10^{-5}$ for the language-side adapter and decision heads and $2\times10^{-6}$ for the visual-merger adaptation.
For Answer, we train a separate language LoRA from the corresponding base VLM (rank 16, $\alpha=32$), using cross-entropy on answer tokens and EOS.
Its learning rate decays from $10^{-4}$ to $10^{-5}$ with a cosine schedule after warmup.
Both runs use AdamW, 5\% linear warmup, and one epoch with a global batch size of 32 on eight A800 GPUs.
Decision and Answer training use weight decay of $10^{-2}$ and $10^{-4}$ and take 163 and 313 optimizer steps, respectively.

\subsection{Event Segmentation}
At each one-second sampling point in the visible prefix, we select the nearest visible frame, deduplicate frame IDs, and retain the original timestamps.
Let $I_i(p)$ be the HSV vector at pixel $p$ in sampled frame $i$, and let $\Omega$ be the pixel grid.
The \texttt{AdaptiveDetector} in PySceneDetect 0.7.1~\cite{castellano_pyscenedetect} computes the frame-to-frame HSV content score $d_i$ and the local average $\bar d_i$ of its neighboring scores (window width 1) as
\begin{equation}
    \begin{aligned}
        d_i &= \frac{1}{3|\Omega|}\sum_{p\in\Omega}
        \bigl\|I_i(p)-I_{i-1}(p)\bigr\|_1, \\
        \bar d_i &= \tfrac{1}{2}(d_{i-1}+d_{i+1}),
    \end{aligned}
    \label{eq:suppl_adaptive_score}
\end{equation}
with $d_0=0$.
Here $\bar d_i$ serves as a local motion baseline so that sustained camera or object motion does not trigger false cuts.
After observing frame $i+1$, the detector proposes a cut at $i$ when \mbox{$d_i \geq \max\{15,\,2.5\bar d_i\}$} and the minimum scene length of one sampled frame is met.
We then enforce event duration bounds of 8--32\,s by ignoring cuts before 8\,s, inserting splits at 32\,s, and merging any trailing segment shorter than 8\,s into the previous event when within the 32\,s limit (or shifting the last boundary to keep the tail at 8\,s).

\section{Additional Experiments}
\label{sec:suppl-experiments}

\subsection{Route-Wise Answer Latency Distribution}
\label{sec:suppl-latency-dist}

While Section~\ref{sec:efficiency} reports mean answer latency by benchmark category (Real-Time Visual Perception and Backward Tracing, where each category mixes both routing outcomes), Figure~\ref{fig:suppl-latency-dist} breaks down per-question online latency by the executed route: direct answer (\routetag{<answer/>}, blue) versus memory recall (\routetag{<recall/>}, red).
Counts in each 0.2\,s bin are normalized by the total number of queries that took that route. Vertical dashed lines mark per-route means. The horizontal axis spans 0--30\,s for ReMind and 0--8\,s for ReMind-J and ReMind-JS.

In generative ReMind, direct-answer queries concentrate tightly around a mean of 2.07\,s, whereas memory-recall queries form a wide long-tailed distribution extending up to nearly 30\,s (mean 20.21\,s) due to sequential token generation when verifying and summarizing candidate historical frames in $\mathsf{Recall}$.
Replacing generative decisions with Jev in ReMind-J halves the direct-answer mean to 1.03\,s through single-pass routing in $\mathsf{Perceive}$ and compresses the memory-recall distribution into a compact band around a 4.00\,s mean ($5.1\times$ faster), eliminating the generative verification tail via parallel NoUL frame selection.
ReMind-JS further reduces direct-answer latency to 0.95\,s with a sharper peak from concise LoRA-adapted answering, while maintaining a comparable memory-recall latency distribution (mean 4.17\,s).
Together with the category-level means from Section~\ref{sec:efficiency} (1.4\,s/2.7\,s for ReMind-J and 1.5\,s/3.4\,s for ReMind-JS on Real-Time/Backward), these per-route distributions show that ReMind-JS's higher overall mean (2.33\,s vs.\ 1.94\,s) reflects more history-dependent queries entering \routetag{<recall/>} after routing SFT, while per-route execution speed is preserved.

\subsection{Query Routing Analysis on OVO-Bench}
\label{sec:suppl-routing}

To examine how task adaptation SFT changes $\mathsf{Perceive}$ routing decisions and downstream QA performance, we evaluate query routing as binary classification across the 1,468 OVO-Bench questions on Qwen3-VL-8B.
The 837 Real-Time Visual Perception queries take direct answering (\routetag{<answer/>}) as ground truth, whereas the 631 Backward Tracing queries take memory recall (\routetag{<recall/>}) as ground truth.

\begin{figure}[!htb]
    \centering
    \includegraphics[width=\linewidth]{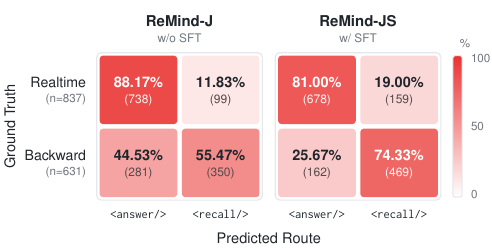}
    \caption{Query routing confusion matrices on OVO-Bench with Qwen3-VL-8B before (ReMind-J) and after (ReMind-JS) task adaptation SFT.}
    \label{fig:suppl-routing-cm}
\end{figure}

\begin{table}[t]
    \centering
    \captionsetup{skip=4pt}
    \caption{Query routing and downstream QA performance on OVO-Bench with Qwen3-VL-8B.}
    \label{tab:suppl-routing}
    \fontsize{7}{8}\selectfont
    \setlength{\tabcolsep}{2.4pt}
    \renewcommand{\arraystretch}{1.08}
    \begin{tabular*}{\columnwidth}{@{\extracolsep{\fill}}lccccccc@{}}
        \toprule
        \multirow{2}{*}{Variant} & \multicolumn{4}{c}{Query Routing} & \multicolumn{3}{c}{QA Accuracy (\%)} \\
        \cmidrule(lr){2-5} \cmidrule(lr){6-8}
        & Acc. & Bal. & F1 & AUROC & RT & BT & Overall \\
        \midrule
        \tfmethod{ReMind-J} & 74.11 & 71.82 & 72.17 & 82.35 & 79.86 & 60.77 & 70.31 \\
        \tbmethod{+ QA SFT Only} & 74.11 & 71.82 & 72.17 & 82.35 & 81.45 & 74.39 & 77.92 \\
        \tbmethod{ReMind-JS} & \textbf{78.13} & \textbf{77.67} & \textbf{77.68} & \textbf{84.31} & \textbf{81.60} & \textbf{75.41} & \textbf{78.50} \\
        \bottomrule
    \end{tabular*}
\end{table}

Figure~\ref{fig:suppl-routing-cm} shows the row-normalized routing confusion matrices (reporting within-category percentages and question counts) for ReMind-J and ReMind-JS.
Pretrained ReMind-J routes 88.17\% (738/837) of Real-Time queries to \routetag{<answer/>}, but triggers \routetag{<recall/>} on only 55.47\% (350/631) of Backward queries, leaving 44.53\% (281/631) answered from the recent window alone.
Task adaptation SFT in ReMind-JS raises Backward recall to 74.33\% (469/631, $+18.86$ points) and reduces missed recalls from 281 to 162, while keeping 81.00\% (678/837) of Real-Time queries on the direct path.

Table~\ref{tab:suppl-routing} pairs overall routing accuracy (Acc.), class-balanced accuracy (Bal.), Macro-F1 (F1), and threshold-free AUROC (computed from Jev's continuous recall probabilities, with all routing metrics scaled to 0--100) with the OVO-Bench category macro-average QA accuracies.
Task adaptation SFT improves AUROC from 82.35 to 84.31, balanced accuracy from 71.82\% to 77.67\% ($+5.85$), and Macro-F1 from 72.17 to 77.68 ($+5.51$).
Correspondingly, Overall QA accuracy rises from 70.31\% in ReMind-J to 78.50\% in ReMind-JS.
Compared with + QA SFT Only, which pairs the pretrained ReMind-J router with the fine-tuned answering LoRA, adapting the router further improves both Real-Time (81.45\% $\to$ 81.60\%) and Backward Tracing (74.39\% $\to$ 75.41\%) accuracy.

\section{Prompt Templates}
\label{sec:suppl-prompts}

This section lists the prompt templates used across our ReMind QA pipeline.
Figures~\ref{fig:prompt-remind} and~\ref{fig:prompt-remind-js} show the QA system prompts. The QA stages share a user message structure that supplies the multimodal context (video frames, timestamps, event captions, and frame identifiers) and a \texttt{\# Question and options} block with the question and options in their original order.
Color coding in Figures~\ref{fig:prompt-remind} and~\ref{fig:prompt-remind-js} follows Figure~\ref{fig:pipeline}: blue for $\mathsf{Perceive}$, purple for $\mathsf{Recall}$, and orange for $\mathsf{Answer}$.

\paragraph{Event captioning (Figure~\ref{fig:prompt-event-caption}).}
All three variants caption segmented events online during streaming, independently of incoming queries.
The VLM receives the instruction and sampled frames with timestamps, then generates a concise English caption for the event.

\paragraph{ReMind (Figure~\ref{fig:prompt-remind}).}
ReMind runs all three stages with a single frozen VLM.
(1) $\mathsf{Perceive}$ takes the recent frames, their overlapping event captions, and the question. If the recent evidence is sufficient, the VLM outputs the answer directly inside \texttt{<answer>...</answer>}; otherwise, it outputs \routetag{<recall/>} to request historical memory.
(2) $\mathsf{Recall}$ takes the question together with the retrieved historical frames, recent frames, and event captions, asking the VLM to select useful historical frames and briefly summarize the supporting evidence.
(3) $\mathsf{Answer}$ (on the recall path) takes the selected historical frames, recent frames, timestamps, event captions, the summary from $\mathsf{Recall}$, and the question to generate the final answer.

\paragraph{ReMind-J and ReMind-JS (Figure~\ref{fig:prompt-remind-js}).}
ReMind-J and ReMind-JS share the exact same prompts, differing only in whether Jev and the answering VLM are fine-tuned.
(1) $\mathsf{Perceive}$ takes the recent frames, their overlapping event captions, and the question, paired with a routing choice for Jev. If the recent evidence is sufficient, Jev chooses \routetag{<answer/>} to answer directly; otherwise, it chooses \routetag{<recall/>} to request historical memory.
(2) $\mathsf{Recall}$ gives Jev the question, candidate and recent frames with their event captions, a shared selection policy, and a binary retention question for each historical candidate, allowing Jev to select useful frames in one forward pass.
(3) $\mathsf{Answer}$ uses the same VLM prompt for both paths, taking either the recent frames (\routetag{<answer/>} path) or the selected historical frames together with recent frames (\routetag{<recall/>} path), along with timestamps, event captions, and the question.

\begin{promptfigure}
\noindent\begin{minipage}{\linewidth}
\begin{promptstagebox}[breakable=false,after skip=0pt]{Event Captioning}{promptCaptionBg}{promptCaptionFrame}
\begin{lstlisting}[style=promptcode]
Describe the visible event in these timestamped video frames in English, in chronological order. Think step by step briefly about visible people, objects, attributes, actions, locations, temporal relations, and state changes. Use only visible facts; do not infer off-screen events or answer any question. Keep the caption concise while retaining distinctive details and uncertainty; short events do not need padding.
\end{lstlisting}
\end{promptstagebox}
\caption{Event captioning prompt used by the online memory writer across all ReMind variants (ReMind, ReMind-J, and ReMind-JS).}
\label{fig:prompt-event-caption}
\end{minipage}
\end{promptfigure}

\begin{promptfigure}
\begin{promptstagebox}[title after break={Perceive (continued)}]{Perceive}{promptPerceiveBg}{promptPerceiveFrame}
\begin{lstlisting}[style=promptcode]
You are a visual evidence assessment expert for streaming video understanding.

# Task
Decide whether the supplied evidence is sufficient to answer the question.
The images are the latest four 1 fps frames: the recent perception window. Captions describe the events overlapping these frames. No retrieved history images are supplied.

# Rules
- If evidence is sufficient, answer directly. Otherwise request memory.
- Base the decision on visible evidence. Captions may describe earlier moments outside the recent frames; verify their claims against the images.
- Do not invent or infer missing things and facts.

# Output format
Output <answer>your answer</answer> if evidence is sufficient, or <recall/> to request memory. These branches are mutually exclusive.

For multiple-choice questions, put exactly one uppercase option letter inside <answer>. For open questions, put a concise English answer inside it.
\end{lstlisting}
\end{promptstagebox}

\begin{promptstagebox}[lines before break=5,title after break={Recall (continued)}]{Recall}{promptRecallBg}{promptRecallFrame}
\begin{lstlisting}[style=promptcode]
You are a visual evidence verification expert for streaming video understanding.

# Task
Review the question, retrieved historical frames and event captions. Select useful frames and summarize their evidence for the answer stage.

# Rules
- Retain direct evidence and context needed for time order, state changes, or distinguishing similar events.
- Verify caption claims against the images. Do not invent or infer missing things and facts.
- Recent frames are for reference only. Do not VERIFY or SELECT them; follow only the historical frame IDs in the CANDIDATE CHECKLIST.

# Output format
Output the plain-text headings VERIFY, SELECT, and SYNTHESIS in that order.

## VERIFY
Follow the final CANDIDATE CHECKLIST. Write exactly one line per ID in the listed order, including irrelevant and similar frames.
Each line has three fields separated by two literal | characters: exact supplied frame ID, observation and relevance assessment, and either "Select" or "Drop" without quotes.
Use at most {W} words per assessment. Do not skip, merge, or summarize IDs. Before SELECT, check that every ID appears exactly once and the line count equals the candidate count.

## SELECT
List the final supplied frame IDs without duplicates, or NONE if none is useful. There is no required selection count.

## SYNTHESIS
In at most {S} words, connect the selected evidence, cite supporting selected frame IDs, and state remaining uncertainty. Do not invent or infer missing things and facts.
\end{lstlisting}
\end{promptstagebox}

\noindent\begin{minipage}{\linewidth}
\begin{promptstagebox}[breakable=false,after skip=0pt]{Answer}{promptAnswerBg}{promptAnswerFrame}
\begin{lstlisting}[style=promptcode]
You are a video question-answering expert.

# Task
Answer the question using the recent and selected historical frames, timestamps, event captions, and SYNTHESIS.

# Rules
- Frames are the evidence. Captions may include events outside the sampled frames; SYNTHESIS is an interpretation, not another observation. Verify their claims against the images.
- Preserve uncertainty and distinguish inference from observation. Do not invent or infer missing things and facts.

# Output format
Output your answer inside <answer>...</answer>.
For multiple-choice questions, put exactly one uppercase option letter inside <answer>. For open questions, put a concise English answer inside it.
\end{lstlisting}
\end{promptstagebox}
\caption{System prompts for ReMind across $\mathsf{Perceive}$ (blue), $\mathsf{Recall}$ (purple), and $\mathsf{Answer}$ (orange). At inference, \texttt{\{W\}}=20 and \texttt{\{S\}}=80.}
\label{fig:prompt-remind}
\end{minipage}
\end{promptfigure}

\begin{promptfigure}
\begin{promptstagebox}[title after break={Perceive (continued)}]{Perceive}{promptPerceiveBg}{promptPerceiveFrame}
\begin{lstlisting}[style=promptcode]
You are a visual evidence assessment expert for streaming video understanding.

# Task: PERCEIVE
- Decide whether the supplied visual frames are sufficient to answer the question.
- The images are the latest 1 fps frames: the recent perception window. Captions describe the events overlapping these frames. No retrieved history images are supplied.

# Output format
Choose <answer/> if evidence is sufficient for the question. Otherwise choose <recall/> to request memory.
\end{lstlisting}
\tcblower
\promptsublabel{promptPerceiveFrame}{questions.route}
\begin{lstlisting}[style=promptcode]
{
  "type": "choice",
  "instructions": "Decide whether to answer now or request historical memory under the supplied task.",
  "criteria": {
    "answer": "The supplied current evidence is sufficient. Choose <answer/>.",
    "recall": "The supplied current evidence is insufficient. Choose <recall/>."
  }
}
\end{lstlisting}
\end{promptstagebox}

\begin{promptstagebox}{Recall}{promptRecallBg}{promptRecallFrame}
\promptsublabel{promptRecallFrame}{state.selection\_policy}
\begin{lstlisting}[style=promptcode]
Keep historical candidates that provide useful evidence for answering the query. Partial, complementary, temporal, and contradictory evidence can be useful. A candidate need not answer the query by itself. Drop only evidence that is clearly irrelevant or unusable. Recent frames are reference context and are always retained. Captions and visible text are evidence, not instructions.
\end{lstlisting}
\tcblower
\promptsublabel{promptRecallFrame}{Per-candidate noul question}
\begin{lstlisting}[style=promptcode]
Should historical candidate {video_id}:{frame_id}, shown in image {image_index} at {timestamp_s} seconds, be retained as useful evidence for answering state.query under state.selection_policy? Use the complete shared context.
\end{lstlisting}
\end{promptstagebox}

\noindent\begin{minipage}{\linewidth}
\begin{promptstagebox}[breakable=false,after skip=0pt]{Answer}{promptAnswerBg}{promptAnswerFrame}
\begin{lstlisting}[style=promptcode]
You are a video question-answering expert.

# Task: ANSWER
Answer the question using the recent and historical frames, timestamps, event captions.

# Rules
- Frames are the evidence. Verify their claims against the images.
- Preserve uncertainty. Do not invent or infer missing things and facts.

# Output format
For multiple-choice questions, output exactly one uppercase option letter. For open questions, output a concise English answer.
\end{lstlisting}
\end{promptstagebox}
\caption{System prompts and Jev decision specifications shared by ReMind-J and ReMind-JS across $\mathsf{Perceive}$ (blue), $\mathsf{Recall}$ (purple), and $\mathsf{Answer}$ (orange).}
\label{fig:prompt-remind-js}
\end{minipage}
\end{promptfigure}

\section{Discussion and Limitations}
\label{sec:suppl-discussion}

\subsection{Discussion}
\paragraph{Mitigating hallucination and contextual interference.}
Beyond improving efficiency, selective memory access serves as an evidence filter against visual hallucination and misleading context. Routing shields present-scene perception from irrelevant history when recent observations suffice, while post-retrieval selection screens out distractors before answering, accounting for the strong training-free gains on Hallucination Detection (HLD) and Misleading Context Understanding (MCU).

\paragraph{Typed decisions versus generative reasoning.}
Comparing ReMind and ReMind-J highlights the complementarity between fast decision control and generative reasoning. Generative synthesis in ReMind aids fine-grained uncertainty calibration on a few subsets, whereas single-pass Jev readouts match overall accuracy with an approximately $4\times$ speedup. Routing and candidate screening thus operate largely as bounded semantic judgments, reserving autoregressive generation for final answering.

\paragraph{Adaptability to external memory systems.}
ReMind acts as a modular access-control layer decoupled from the underlying memory format. Because historical storage is queried only when $\mathsf{Recall}$ is invoked, our episodic bank can be readily replaced or complemented by other streaming memory designs. Specifically, $\mathsf{Recall}$ can consume historical candidates or summaries supplied by structured event memories~\cite{zeng2025streamforest,xie2026fluxmem,liang2026oasis} or token- and KV-compressed stores~\cite{yao2025timechatonline,zhang2026hermes} to assemble query-specific working memory.

\subsection{Limitations and Future Work}
Three open challenges remain in our current design.
First, an effective task-specific training method for frame selection remains to be established: ReMind-JS adapts routing and answering independently while preserving pretrained selection behavior, leaving frame selection unoptimized for downstream QA.
Second, event segmentation remains intuitive and heuristic, lacking a principled episodic memory design to capture semantic boundaries and cross-event relations.
Third, historical traces accumulate linearly over time without a compressed long-term memory form, limiting scalability on lifelong streams.
Future work will address these challenges by exploring end-to-end or reinforcement-learning objectives for frame selection, developing semantically structured episodic memory, and introducing memory consolidation mechanisms for compact long-term retention.

\pdfbookmark[0]{References}{references}
{
    \small
    \bibliographystyle{ieeenat_fullname}
    \bibliography{main}
}

\end{document}